\documentclass[10pt,journal]{IEEEtran}
\ifdefined\pdfobjcompresslevel
\fi
\usepackage{cite}
\usepackage{amsmath,amssymb}
\usepackage{graphicx}
\usepackage{makecell,multirow,tabularx}
\usepackage{orcidlink}
\hypersetup{colorlinks=true,linkcolor=blue,citecolor=blue,urlcolor=blue}
\begin{document}
\title{RaSTAR: Joint Multi-Person Tracking and Interaction-Aware Activity Recognition in Motion with mmWave Radar
}

\author{Zichao Shen\,\orcidlink{0000-0002-4809-5905}, Shuai Yang\,\orcidlink{0000-0003-3572-516X}, Atar Babgei\,\orcidlink{0000-0002-0210-9419}, Gregory Davis\,\orcidlink{0000-0003-3312-4942}, Michael Crisp\,\orcidlink{0000-0002-3548-9235}, and Julie A. McCann\,\orcidlink{0000-0001-9786-7257}%

\thanks{This work has been submitted to the IEEE for possible
publication. Copyright may be transferred without notice,
after which this version may no longer be accessible.}
\thanks{Ethical approval for this data collection was granted by the Science, Engineering and Technology Research Ethics Committee (SETREC) at Imperial College London (RGIT Approval No. 8357180). Written informed consent was obtained from all participants.}%
\thanks{Zichao Shen, Atar Babgei, and Julie A. McCann are with Imperial College London, London, U.K. (e-mail: zichao.shen@imperial.ac.uk; a.babgei22@imperial.ac.uk; j.mccann@imperial.ac.uk).}%
\thanks{Shuai Yang, Gregory Davis, and Michael Crisp are with the University of Cambridge, Cambridge, U.K. (e-mail: sy313@cam.ac.uk; gjd1000@cam.ac.uk; mjc87@cam.ac.uk).}%
\thanks{ORCID: Zichao Shen, \mbox{0000-0002-4809-5905}; Shuai Yang, \mbox{0000-0003-3572-516X}; Atar Babgei, \mbox{0000-0002-0210-9419}; Gregory Davis, \mbox{0000-0003-3312-4942}; Michael Crisp, \mbox{0000-0002-3548-9235}; Julie A. McCann, \mbox{0000-0001-9786-7257}.}}

\maketitle

\begin{abstract}
Multi-person activity recognition requires separating simultaneous activities, maintaining individual trajectories, and identifying participants' roles during interactions. We propose an end-to-end millimetre-wave (mmWave) radar system, RaSTAR (mmWave Radar Sensing, Tracking and Activity Recognition), for continuous person-level activity recognition of multiple moving people. From preprocessed scene-level range--azimuth and range--Doppler maps, we use persistent person queries to form a unified representation for jointly estimating each person's presence, position, radial velocity, within-sequence track ID, and activity at every frame, without explicit detection-to-track association. Causal temporal modelling tracks each person's changing activity, while frame-level person-specific annotations enable separate estimations for interacting participants, i.e., initiating and receiving roles. We collect the RaSTAR-Dataset, comprising 9 participants across 11 scenarios and 12 activity classes, with aligned frame-level, person-specific state, track ID, and activity annotations. Under trial-held-out testing, mean Position MAE is 0.082\,m and Matched Activity Macro F1 is 90.81\% with predictions matched to reference positions within 1.0\,m. Mean HOTA and IDF1 are 91.15\% and 99.38\%, respectively. Participant-held-out cross-validation yields a mean Position MAE of 0.108\,m and Matched Activity Macro F1 of 68.48\% at the same distance threshold.
\end{abstract}


\section{Introduction}\label{sec: Introduction}
\IEEEPARstart{U}{nderstanding} human activity and interactions in shared spaces requires knowing who is present, where each person is moving, and what each person is doing over time. These attributes must remain associated with the same individual as people approach, interact, and separate. Identifying participants' initiating and receiving roles is also important in interaction recognition. For example, stabbing and being stabbed describe complementary roles in the same event; assigning these roles to the wrong participants changes the interpretation even if both activities are recognised. Compared with vision-based methods, millimetre-wave (mmWave) radar provides spatial and motion measurements without recording visual appearance, making it more suitable for privacy-sensitive human sensing~\cite{rahman2024mmvr,fan2026m4human}.

Radar-based human sensing now spans target detection and tracking~\cite{wang2021rodnet,dell2024radarmotr}, as well as activity classification~\cite{singh2019radhar,wu2026radmamba}. Several multi-user radar systems construct person-specific activity inputs from estimated locations and tracks~\cite{sen2024mars,han2025multiuser,feng2026micromotion}. When two people interact while moving, their radar signals can overlap, making it difficult to tell whose motion is being observed. The pipeline must keep each person’s activity estimate aligned with their own trajectory across frames, since a misassigned estimate can mix initiating and receiving roles. This motivates learning a shared person representation that links where each person is and what they are doing throughout the interaction.

Three design goals guide our approach. First, the system should recognise each person's activities, such as coercion, while they continue moving. Existing studies focus on participants at fixed positions or treat locomotion separately~\cite{dang2024multiperson,sen2024mars,feng2026micromotion}, leaving open how reliably they can recognise actions performed while walking. Second, interaction recognition should distinguish the initiating and receiving participants. In security monitoring, for example, linking these roles to individual trajectories can help responders locate a person who may need assistance, even after participants move apart. Event-level categories leave these roles unspecified~\cite{zhang2025mmhiu,zhou2025mmmulti}. Third, spatial and activity estimations should remain associated with the same person over time. Some radar systems use estimated tracks to assemble person-specific activity inputs~\cite{zeng2022multihar,sen2024mars,feng2026micromotion}. If two tracks swap identities, the classifier may receive a sequence that mixes radar signals from the wrong target, degrading recognition performance.

\begin{figure}[!t]
    \centering
    \includegraphics[width=\linewidth]{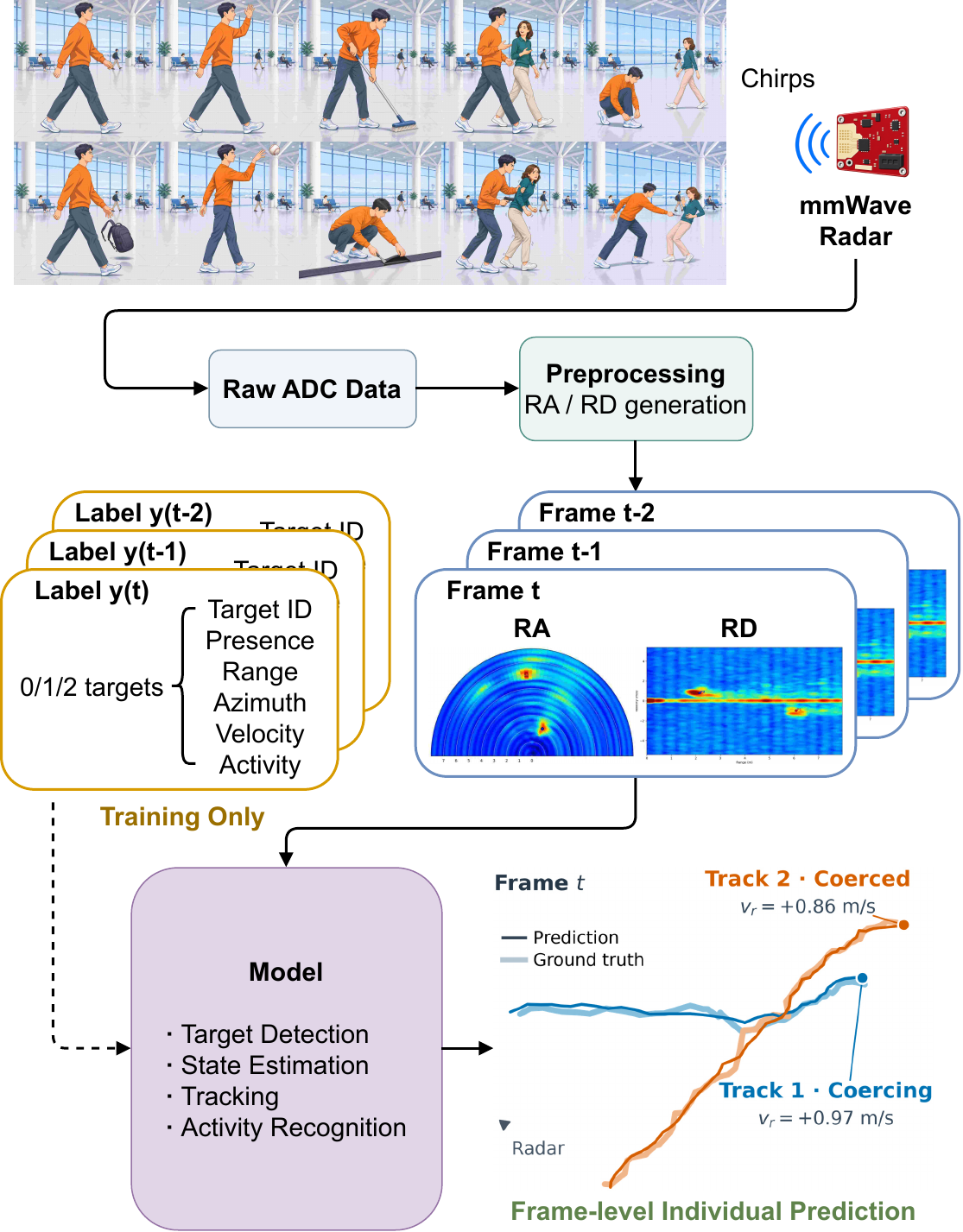}
    \caption{RaSTAR system overview. Synchronous RA and RD maps form the input sequence. Person-level labels provide supervision during training.}
    \label{fig: System overview}
\end{figure}

We pursue these goals in RaSTAR (mmWave Radar Sensing, Tracking and Activity Recognition) by learning one evolving representation for each person from scene-level range--azimuth (RA) and range--Doppler (RD) maps. Spatial estimation and activity recognition share persistent queries, enabling continuous activity recognition without requiring people to stop moving. This removes the need to reconstruct activity inputs from intermediate locations or track associations. Fig.~\ref{fig: System overview} illustrates the flow from radar measurements to person-level predictions. The contributions of this paper can be summarised as:
\begin{itemize}
    \item We propose RaSTAR, an end-to-end mmWave radar system that distinguishes initiating and receiving participants in the same interaction while tracking multiple people in motion and recognising each person's activity.
    \item We combine scene-level RA and RD features in persistent person queries for localisation and tracking. A causal temporal Transformer uses each query's history to predict the corresponding person's activity at every frame.
    \item We evaluate RaSTAR using trial-held-out testing and participant-held-out cross-validation, with additional interaction-role analysis, baseline comparisons, and ablation studies on our RaSTAR-Dataset.
\end{itemize}

\section{Background and Related Work}
\subsection{Human Localisation and Tracking}
Camera-based methods can locate people and maintain their identities across frames, as illustrated by DETR, TrackFormer, and MOTR~\cite{carion2020detr,meinhardt2022trackformer,zeng2022motr}. Radar provides range and radial motion information for person sensing without recording visual appearance~\cite{sen2024mars,rahman2024mmvr}. Several radar systems group points and use temporal association to follow individual people~\cite{wei2025mapcc,zeng2022multihar,han2025multiuser}. The quality of a point cloud depends in part on which reflections survive detection. Pre-detection feature maps therefore offer a complementary representation. RODNet uses RA maps for detection, and RadarMOTR uses RD maps for tracking~\cite{wang2021rodnet,dell2024radarmotr}.

Other contactless modalities provide useful context for this trade-off. DR-SPAAM detects people from 2D LiDAR scans, where the geometry available for detection depends on the scan plane~\cite{jia2020drspaam}. Widar2.0 uses a single Wi-Fi link for passive tracking by estimating the propagation properties of reflections from a person~\cite{qian2018widar2}. Radar can represent scene geometry and radial motion within each frame. RA describes how reflected energy is distributed over range and azimuth, while RD describes how radial motion varies with range. These representations offer spatial and motion evidence that can be considered jointly when following moving people.

\subsection{Human Activity and Interaction Recognition}
Radar classifiers use representations such as point clouds or Doppler spectrograms to describe movement. RadHAR models activity from radar points, while RadMamba and SelaFD extract temporal motion features from spectrograms~\cite{singh2019radhar,wu2026radmamba,wang2025selafd}. In multi-person scenes, tracking provides a way to maintain correspondence between each person and the observations used for classification~\cite{zeng2022multihar,sen2024mars,feng2026micromotion}. The quality of person-specific inputs can depend on the continuity of the estimated tracks. Recognising another action during ongoing locomotion puts additional demands on this correspondence.

Point-cloud classifiers can encode points in a regular spatial grid or process person-specific point sequences. For example, m-Activity constructs a local representation from points associated with a detected person, and Multi-HAR uses tracked observations to classify activities in multi-person scenes~\cite{wang2021mactivity,zeng2022multihar}. A related approach is to use person tracks to construct temporal motion features from radar maps, as in MARS and the work of Feng et al.~\cite{sen2024mars,feng2026micromotion}. Both routes require a consistent link between an estimated person track and the observations presented to the classifier.

Interaction recognition adds the problem of assigning distinct roles to the members of a shared event. Methods such as mmHIU and mmMulti address interaction classification at the event level~\cite{zhang2025mmhiu,zhou2025mmmulti}. In person-level sensing, knowing the interaction class still leaves open whose action was recognised. Associating each role with a trajectory provides the activity history of each participant as the interaction unfolds.

\subsection{Radar Datasets}
Single-person radar datasets such as RadHAR, MM-Fi, and MiliPoint support activity recognition and, in some cases, body-motion analysis~\cite{singh2019radhar,yang2023mmfi,cui2023milipoint}. RT-Pose and MMVR include moving people and multi-person recordings, and M4Human provides geometry and trajectories derived from motion capture~\cite{ho2024rtpose,rahman2024mmvr,fan2026m4human}. In the interaction recordings, mmMulti assigns categories at the clip level, and MMVR provides geometric annotations for participants in conversations~\cite{zhou2025mmmulti,rahman2024mmvr}. This leaves a role-level annotation gap for evaluation that jointly considers localisation, identity continuity, and what each person does during an interaction.

The data representation and the annotation granularity answer different questions. HuPR provides recordings from orthogonally mounted radars for pose estimation, and mmPoint extends a subset of those recordings with pseudo-3D human point-cloud annotations~\cite{lee2023hupr,xie2023mmpoint}. These labels describe body geometry. Evaluating whether a changing activity remains assigned to the right person additionally requires a temporal link between observations, an identity, and the person's activity label.

\section{Task and System Overview}
RaSTAR addresses continuous radar sensing at the level of individual people. The input is a temporal sequence of scene-level RA and RD maps. At each frame, the system estimates person presence, range, azimuth, radial velocity, and an activity label. Each active output carries a track ID scoped to its recording. These outputs allow the same track to describe both a person's motion through the scene and changes in that person's activity.

A persistent representation links the predictions for an individual across frames. The representation is updated from the current radar observation and retains temporal context for activity recognition. The activity estimate is causal and can change as the person continues to move. During a shared interaction, complementary activities are assigned at the person level. For example, an initiating participant and a receiving participant can have different activity labels within the same time interval. This formulation keeps the identity needed for tracking and the role needed for interaction recognition in the same output.

The reference annotations provide frame-level physical states, within-trial identities, and person-specific activity labels. These annotations support joint supervision of spatial and temporal outputs and allow the evaluation to distinguish identity continuity from classification accuracy. A frame-level class score evaluates which activity was recognised for a spatially matched person. A tracking score evaluates whether person identities are preserved along the corresponding trajectories.

\section{Experimental Evaluation}
\subsection{Recording Setup}
\begin{figure}[!htb]
    \centering
    \includegraphics[width=0.57\linewidth]{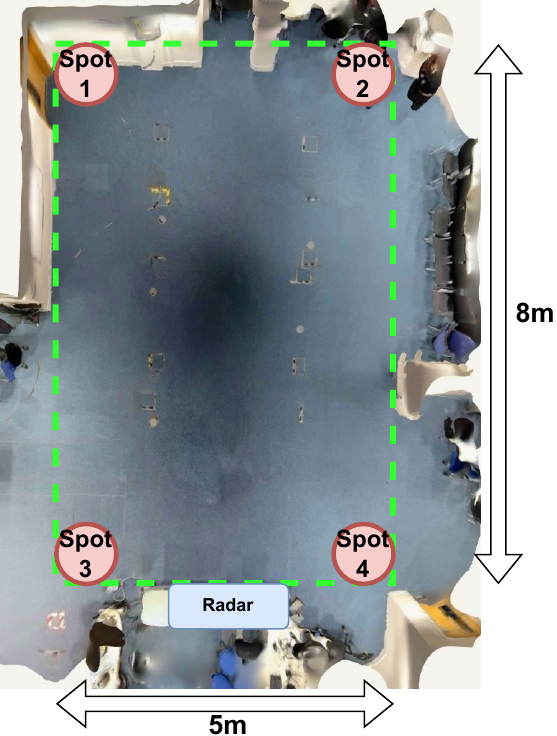}
    \caption{Overhead view of the recording area and participant entry and exit locations.}
    \label{fig: Room layout}
\end{figure}

\begin{figure}[!htb]
    \centering
    \includegraphics[width=\linewidth]{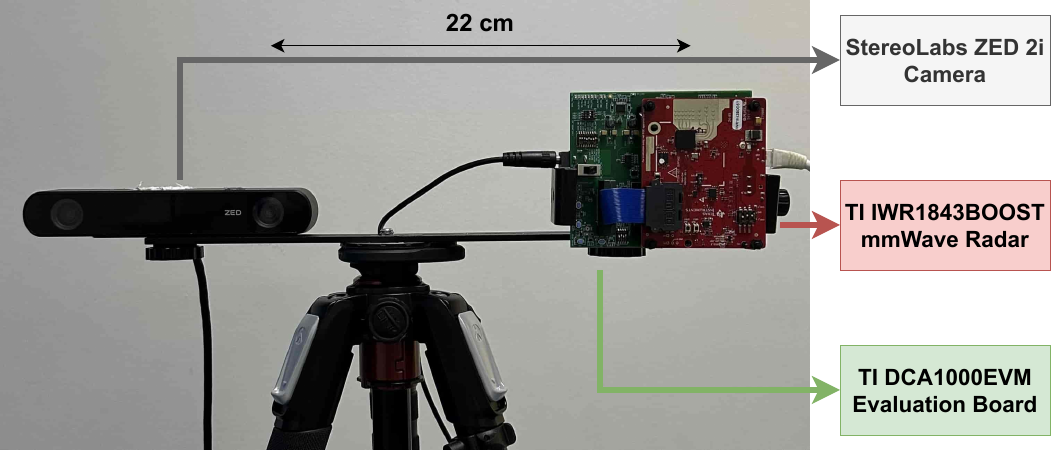}
    \caption{Radar and camera platform used for data collection.}
    \label{fig: Radar front}
\end{figure}

The recording area is shown in Fig.~\ref{fig: Room layout}. The radar and reference camera share a sensing platform (Fig.~\ref{fig: Radar front}). Table~\ref{tab: Radar config} gives the radar acquisition parameters.

\begin{table}[!htb]
    \centering
    \caption{IWR1843BOOST radar configuration.}
    \label{tab: Radar config}
    \footnotesize
    \renewcommand{\arraystretch}{1.1}
    \begin{tabular*}{\columnwidth}{@{\extracolsep{\fill}}lr@{}}
        \hline
        \textbf{Parameter} & \textbf{Value} \\ \hline
        Transmitters / receivers & 3 / 4 \\
        Virtual channels & 12 \\
        Start frequency & 77 GHz \\
        Frequency slope & 100 MHz/$\mu$s \\
        Idle / ramp time & 40 / 20 $\mu$s \\
        ADC start time & 7 $\mu$s \\
        ADC samples per chirp & 128 \\
        ADC sampling rate & 10.666 MS/s \\
        Chirps per transmitter per frame & 128 \\
        Total chirps per frame & 384 \\
        Frame period / frame rate & 100 ms / 10 Hz \\ \hline
        Nominal maximum range & 16 m \\
        Range resolution & 0.125 m \\
        Maximum velocity & $\pm$ 5.408 m/s \\
        Velocity resolution & 0.0845 m/s \\
        \hline
    \end{tabular*}
\end{table}

\subsection{Dataset and Protocols}
RaSTAR-Dataset contains 9 participants. Its 11 scenarios cover single-person and two-person recordings, including interactions performed during movement. The reference labels cover 12 activities, with separate classes for the initiating and receiving participants in role-specific interactions. Each recording provides aligned radar observations and person-level annotations.

The trial-held-out protocol evaluates unseen recordings. All frames of a trial stay together, and eight runs share the same test set. The participant-held-out protocol uses four folds, with a distinct participant pair held out in each fold and the remaining unpaired participant retained in training. We repeat the four-fold procedure four times. Reported standard deviations are population standard deviations across the eight trial-held-out runs or across the four participant-held-out round means, each of which gives equal weight to its folds.

\subsection{Metrics}
Count accuracy and count macro F1 measure how well the system estimates the number of people in each frame. For localisation and activity evaluation, a matching gate is the maximum ground-plane distance between a predicted and a reference position that permits a match. We use one-to-one Hungarian matching at gates from 0.2 to 1.0\,m. Localisation Recall is the fraction of reference person-frames matched within the gate. The position, range, azimuth, and radial velocity errors are mean absolute errors over the resulting matches.

Matched Activity Macro Recall and Macro F1 assess class predictions for spatially matched people. End-to-end (E2E) Macro F1 additionally accounts for unmatched reference and predicted people as misses and false positives for their respective classes. Tracking is evaluated with Higher Order Tracking Accuracy (HOTA)~\cite{luiten2020hota}, identity F1 (IDF1), and identity switches (IDSW). HOTA averages over a range of spatial similarity thresholds, and IDF1 and IDSW use a matching distance of 0.5\,m.

\subsection{Overall Performance}
For both protocols, count accuracy and count macro F1 exceed 98\% (Table~\ref{tab: count_tracking}). Trial-held-out testing yields a HOTA of 91.15\% and an IDF1 of 99.38\%, while participant-held-out cross-validation yields 87.40\% and 98.63\%, respectively. These results show that the system generally maintains identity continuity even when the people held out for evaluation were absent from training. Identity switches remain more frequent under the participant-held-out protocol.

\begin{table}[!t]
    \centering
    \footnotesize
    \renewcommand{\arraystretch}{1.14}
    \caption{Counting and tracking results under both protocols (mean $\pm$ SD).}
    \label{tab: count_tracking}
    \begin{tabular*}{\columnwidth}{@{\extracolsep{\fill}}lcc@{}}
        \hline
        Metric & Trial-held-out & Participant-held-out \\
        \hline
        Count accuracy (\%) & $98.86\pm0.05$ & $98.27\pm0.06$ \\
        Count macro F1 (\%) & $98.86\pm0.05$ & $98.27\pm0.06$ \\
        HOTA (\%) & $91.15\pm0.26$ & $87.40\pm0.67$ \\
        IDF1 (\%) & $99.38\pm0.04$ & $98.63\pm0.16$ \\
        IDSW & $7.12\pm5.67$ & $21.69\pm9.00$ \\
        \hline
    \end{tabular*}
\end{table}

At the 1.0\,m gate, position MAE is 0.082\,m in the trial-held-out test and 0.108\,m under participant-held-out cross-validation (Table~\ref{tab: Localisation activity performance}). Localisation Recall already exceeds 98\% at 0.4\,m under both protocols. Wider gates add relatively few spatial matches, and matched activity scores remain nearly unchanged. The change in coverage is more pronounced between the 0.2 and 0.4\,m gates, where E2E Activity Macro F1 increases under both protocols. The lower MAE at stricter gates reflects the smaller set of closer matches and is interpreted alongside the corresponding reduction in recall.

At 1.0\,m, Matched Activity Macro F1 moves from 90.81\% in the trial-held-out test to 68.48\% in participant-held-out cross-validation. The corresponding E2E Activity Macro F1 values are 90.60\% and 68.21\%, a small difference from the matched scores at this gate. The drop in activity performance on unseen people is larger than the corresponding change in localisation or identity continuity, highlighting participant generalisation as a distinct challenge for activity recognition.

\begin{table*}[!t]
    \centering
    \renewcommand{\arraystretch}{1.2}
    \footnotesize
    \setlength{\tabcolsep}{3pt}
    \caption{Localisation and activity across matching gates under the two protocols. Values are mean $\pm$ SD across 8 trial-held-out test runs or across 4 participant-held-out CV round means.}
    \label{tab: Localisation activity performance}
    \renewcommand{\tabularxcolumn}[1]{m{#1}}
    \begin{tabular*}{\textwidth}{@{\extracolsep{\fill}}lccccc|ccc@{}}
        \hline
        \makecell[l]{Gate\\(m)} & \makecell{Loc. Recall\\(\%) $\uparrow$} & \makecell{Pos. MAE\\(m) $\downarrow$} & \makecell{Range MAE\\(m) $\downarrow$} & \makecell{Az. MAE\\($^\circ$) $\downarrow$} & \makecell{Vel. MAE\\(m/s) $\downarrow$} & \makecell{Act. Macro\\Recall (\%) $\uparrow$} & \makecell{Act. Macro\\F1 (\%) $\uparrow$} & \makecell{E2E Act.\\Macro F1 (\%) $\uparrow$} \\
        \hline
        \multicolumn{6}{l|}{Trial-held-out test} & \multicolumn{3}{l}{} \\
        0.2 & $96.65\pm0.40$ & $0.077\pm0.001$ & $0.052\pm0.001$ & $0.687\pm0.015$ & $0.062\pm0.001$ & $90.90\pm0.45$ & $90.79\pm0.58$ & $87.71\pm0.63$ \\
        0.4 & $99.56\pm0.03$ & $0.082\pm0.002$ & $0.055\pm0.001$ & $0.721\pm0.020$ & $0.062\pm0.001$ & $90.92\pm0.45$ & $90.81\pm0.56$ & $90.54\pm0.57$ \\
        0.6 & $99.62\pm0.03$ & $0.082\pm0.002$ & $0.055\pm0.001$ & $0.723\pm0.020$ & $0.062\pm0.001$ & $90.92\pm0.44$ & $90.81\pm0.56$ & $90.59\pm0.57$ \\
        0.8 & $99.63\pm0.03$ & $0.082\pm0.002$ & $0.055\pm0.001$ & $0.723\pm0.020$ & $0.062\pm0.001$ & $90.92\pm0.44$ & $90.81\pm0.56$ & $90.60\pm0.57$ \\
        1.0 & $99.63\pm0.03$ & $0.082\pm0.002$ & $0.055\pm0.001$ & $0.723\pm0.020$ & $0.062\pm0.001$ & $90.92\pm0.44$ & $90.81\pm0.56$ & $90.60\pm0.57$ \\
        \hline
        \multicolumn{6}{l|}{Participant-held-out CV} & \multicolumn{3}{l}{} \\
        0.2 & $89.41\pm1.68$ & $0.089\pm0.002$ & $0.059\pm0.001$ & $0.830\pm0.022$ & $0.075\pm0.002$ & $69.77\pm0.62$ & $68.32\pm1.00$ & $60.59\pm1.97$ \\
        0.4 & $98.50\pm0.28$ & $0.104\pm0.004$ & $0.067\pm0.002$ & $0.960\pm0.045$ & $0.077\pm0.002$ & $69.87\pm0.62$ & $68.48\pm0.99$ & $67.70\pm1.10$ \\
        0.6 & $99.29\pm0.09$ & $0.107\pm0.005$ & $0.068\pm0.002$ & $0.986\pm0.051$ & $0.078\pm0.002$ & $69.86\pm0.60$ & $68.48\pm0.98$ & $68.14\pm1.00$ \\
        0.8 & $99.44\pm0.05$ & $0.108\pm0.005$ & $0.069\pm0.002$ & $0.994\pm0.052$ & $0.078\pm0.002$ & $69.86\pm0.60$ & $68.48\pm0.98$ & $68.19\pm0.99$ \\
        1.0 & $99.49\pm0.04$ & $0.108\pm0.005$ & $0.069\pm0.002$ & $0.997\pm0.054$ & $0.078\pm0.002$ & $69.86\pm0.60$ & $68.48\pm0.98$ & $68.21\pm0.99$ \\
        \hline
    \end{tabular*}
\end{table*}

\subsection{Interaction Roles}
At the 1.0\,m matching gate, both coercion roles retain Matched F1 above 85\% under participant-held-out cross-validation. Stabbing is harder to recognise in the initiating role, with a Matched F1 of 55.04\%. Its confusion with walking is consistent with the short duration of the initiating movement and the difficulty of classifying its activity boundaries at frame level.

\subsection{Comparison with Existing Methods}
Table~\ref{tab: Method comparison} compares methods on the trial-held-out test using the metrics applicable to each output. CA-CFAR and RODNet supply detections and are paired with Kalman tracking. RODNet--Kalman achieves a Localisation Recall of 99.84\%, alongside a HOTA of 70.03\% and a lower count accuracy than RaSTAR. The metrics capture complementary aspects of performance because detecting a reference person and maintaining the same identity over time are distinct requirements.

RadMamba and SelaFD are activity classifiers evaluated with ground-truth-range RD crops. Their scores quantify classification with the subject range provided. MPAR, Multi-HAR, and MARS jointly produce spatial and activity outputs from estimated person observations, so the table gives both Matched and E2E activity scores for these pipelines. In the full comparison, MARS achieves an IDF1 of 84.38\% and an E2E Activity Macro F1 of 60.08\%. RaSTAR reaches 99.38\% and 90.60\%, respectively, alongside a position MAE of 0.082\,m.

The difference between Matched and E2E Macro F1 is particularly relevant in the comparison of full pipelines. MARS attains a Matched Activity Macro F1 of 67.94\%, while Multi-HAR attains 60.90\%. Their E2E scores are 60.08\% and 33.94\%, respectively, once missed and unmatched person-frames are included. Reporting both metrics shows how activity classification conditional on a spatial match translates to performance at the level of the complete system.

\begin{table*}[htb]
    \centering
    \footnotesize
    \renewcommand{\arraystretch}{1.2}
    \renewcommand{\tabularxcolumn}[1]{m{#1}}
    \setlength{\tabcolsep}{1.5pt}
    \caption{Stage-wise comparison under trial-held-out testing (equal-run means). Localisation uses a $1$\,m gate and tracking uses $D=0.5$\,m. Bold denotes the best reported mean in each column; activity scores use the input and scoring conditions described in the text. A dash indicates an unsupported output.}
    \label{tab: Method comparison}
    \def\comparisonTable{%
    \fontsize{7.5}{8}\selectfont
    \begin{tabular}{l|c|cc|cc|ccc|ccc}
        \hline
        \multirow{2}{*}{Method} & \multirow{2}{*}{Input} & Count Acc. & Count Macro & Loc. Recall & Pos. MAE & HOTA & IDF1 & IDSW & Act. Macro & Act. Macro & E2E Act. Macro \\
         &  & (\%) $\uparrow$ & F1 (\%) $\uparrow$ & (\%) $\uparrow$ & (m) $\downarrow$ & (\%) $\uparrow$ & (\%) $\uparrow$ & (count) $\downarrow$ & Recall (\%) $\uparrow$ & F1 (\%) $\uparrow$ & F1 (\%) $\uparrow$ \\
        \hline
        CA-CFAR + Kalman & RA & $68.07$ & $55.43$ & $93.81$ & $0.126$ & $60.11$ & $68.81$ & $1094.00$ & - & - & - \\[4pt]
        RODNet + Kalman~\cite{wang2021rodnet} & RA & $82.41$ & $84.97$ & $\boldsymbol{99.84}$ & $0.087$ & $70.03$ & $74.72$ & $2204.75$ & - & - & - \\[4pt]
        RadMamba~\cite{wu2026radmamba} & GT-range RD & - & - & - & - & - & - & - & $70.12$ & $73.45$ & - \\[4pt]
        SelaFD~\cite{wang2025selafd} & GT-range RD & - & - & - & - & - & - & - & $75.45$ & $78.38$ & - \\[4pt]
        MPAR~\cite{dang2024multiperson} & Point clouds & $63.08$ & $63.67$ & $79.60$ & $0.181$ & $42.96$ & $52.52$ & $8940.00$ & $30.03$ & $34.34$ & $24.73$ \\[4pt]
        Multi-HAR~\cite{zeng2022multihar} & Point clouds & $49.94$ & $50.09$ & $69.19$ & $0.218$ & $46.50$ & $60.67$ & $661.00$ & $58.56$ & $60.90$ & $33.94$ \\[4pt]
        MARS~\cite{sen2024mars} & Point clouds/RD & $86.87$ & $86.32$ & $91.66$ & $0.179$ & $67.07$ & $84.38$ & $554.00$ & $65.28$ & $67.94$ & $60.08$ \\[4pt]
        RaSTAR (ours) & RA/RD & $\boldsymbol{98.86}$ & $\boldsymbol{98.86}$ & $99.63$ & $\boldsymbol{0.082}$ & $\boldsymbol{91.15}$ & $\boldsymbol{99.38}$ & $\boldsymbol{7.12}$ & $\boldsymbol{90.92}$ & $\boldsymbol{90.81}$ & $\boldsymbol{90.60}$ \\[4pt]
        \hline
    \end{tabular}%
    }
    \newsavebox{\comparisonNaturalWidth}
    \sbox{\comparisonNaturalWidth}{\comparisonTable}
    \setlength{\tabcolsep}{\dimexpr\tabcolsep+(\textwidth-\wd\comparisonNaturalWidth)/24\relax}
    \comparisonTable
\end{table*}

\section{Conclusion}\label{sec: Conclusion}
We presented RaSTAR, an end-to-end mmWave radar system for frame-level localisation, tracking, and activity recognition of multiple moving people. Persistent person queries provide a shared representation for spatial and behavioural outputs without explicit point-cloud clustering, per-person RD extraction, or external detection-to-track association. Person-specific activity recognition distinguishes between initiating and receiving interaction roles, including actions performed during continued movement.

The evaluation demonstrates strong person-count estimation, localisation, tracking, and activity recognition under trial-held-out testing. Participant-held-out evaluation reveals a larger challenge in generalising activity recognition to unseen people, despite retained spatial and tracking performance.

\section*{Acknowledgment}\label{sec: Acknowledgment}
We thank the 9 participants for their time and contributions to the data collection.



\begin{thebibliography}{10}
\providecommand{\url}[1]{#1}
\csname url@samestyle\endcsname
\providecommand{\newblock}{\relax}
\providecommand{\bibinfo}[2]{#2}
\providecommand{\BIBentrySTDinterwordspacing}{\spaceskip=0pt\relax}
\providecommand{\BIBentryALTinterwordstretchfactor}{4}
\providecommand{\BIBentryALTinterwordspacing}{\spaceskip=\fontdimen2\font plus
\BIBentryALTinterwordstretchfactor\fontdimen3\font minus
  \fontdimen4\font\relax}
\providecommand{\BIBforeignlanguage}[2]{{%
\expandafter\ifx\csname l@#1\endcsname\relax
\typeout{** WARNING: IEEEtran.bst: No hyphenation pattern has been}%
\typeout{** loaded for the language `#1'. Using the pattern for}%
\typeout{** the default language instead.}%
\else
\language=\csname l@#1\endcsname
\fi
#2}}
\providecommand{\BIBdecl}{\relax}
\BIBdecl

\bibitem{rahman2024mmvr}
\BIBentryALTinterwordspacing
M.~M. Rahman, R.~Yataka, S.~Kato, P.~Wang, P.~Li, A.~Cardace, and P.~Boufounos,
  ``{MMVR: Millimeter-wave Multi-View Radar Dataset and Benchmark for Indoor
  Perception},'' in \emph{Computer Vision -- ECCV 2024}, 2025, pp. 306--322.
  [Online]. Available: \url{https://www.merl.com/publications/TR2024-117}
\BIBentrySTDinterwordspacing

\bibitem{fan2026m4human}
\BIBentryALTinterwordspacing
J.~Fan, Y.~Zhou, Y.~Yang, X.~Cui, J.~Zhang, L.~Xie, J.~Yang, C.~X. Lu, and
  F.~Ding, ``{M4Human: A Large-Scale Multimodal mmWave Radar Benchmark for
  Human Mesh Reconstruction},'' in \emph{Proceedings of the IEEE/CVF Conference
  on Computer Vision and Pattern Recognition (CVPR)}, Jun. 2026, pp.
  42\,836--42\,846. [Online]. Available:
  \url{https://openaccess.thecvf.com/content/CVPR2026/html/Fan_M4Human_A_Large-Scale_Multimodal_mmWave_Radar_Benchmark_for_Human_Mesh_CVPR_2026_paper.html}
\BIBentrySTDinterwordspacing

\bibitem{wang2021rodnet}
\BIBentryALTinterwordspacing
Y.~Wang, Z.~Jiang, X.~Gao, J.-N. Hwang, G.~Xing, and H.~Liu, ``{RODNet: Radar
  Object Detection Using Cross-Modal Supervision},'' in \emph{Proceedings of
  the IEEE/CVF Winter Conference on Applications of Computer Vision}, 2021, pp.
  504--513. [Online]. Available:
  \url{https://openaccess.thecvf.com/content/WACV2021/html/Wang_RODNet_Radar_Object_Detection_Using_Cross-Modal_Supervision_WACV_2021_paper.html}
\BIBentrySTDinterwordspacing

\bibitem{dell2024radarmotr}
\BIBentryALTinterwordspacing
M.~Dell, W.~Bradfisch, S.~Schober, and C.~Kl{\"o}ck, ``{RadarMOTR: Multi-Object
  Tracking with Transformers on Range-Doppler Maps},'' in \emph{2024
  International Radar Conference (RADAR)}, 2024, pp. 1--6. [Online]. Available:
  \url{https://doi.org/10.1109/RADAR58436.2024.10994166}
\BIBentrySTDinterwordspacing

\bibitem{singh2019radhar}
\BIBentryALTinterwordspacing
A.~D. Singh, S.~S. Sandha, L.~Garcia, and M.~Srivastava, ``{RadHAR: Human
  Activity Recognition from Point Clouds Generated through a Millimeter-wave
  Radar},'' in \emph{Proceedings of the 3rd ACM Workshop on Millimeter-wave
  Networks and Sensing Systems}, 2019, pp. 51--56. [Online]. Available:
  \url{https://doi.org/10.1145/3349624.3356768}
\BIBentrySTDinterwordspacing

\bibitem{wu2026radmamba}
\BIBentryALTinterwordspacing
Y.~Wu, F.~Fioranelli, and C.~Gao, ``{RadMamba: Efficient Human Activity
  Recognition Through a Radar-Based Micro-Doppler-Oriented Mamba State-Space
  Model},'' \emph{IEEE Transactions on Radar Systems}, vol.~4, pp. 261--272,
  2026. [Online]. Available: \url{https://arxiv.org/abs/2504.12039}
\BIBentrySTDinterwordspacing

\bibitem{sen2024mars}
\BIBentryALTinterwordspacing
A.~Sen, A.~Das, S.~Pradhan, and S.~Chakraborty, ``{Continuous Multi-user
  Activity Tracking via Room-Scale mmWave Sensing},'' in \emph{2024 23rd
  ACM/IEEE International Conference on Information Processing in Sensor
  Networks (IPSN)}, 2024, pp. 163--175. [Online]. Available:
  \url{https://www.swadhinpradhan.com/papers/ipsn24_revision_final.pdf}
\BIBentrySTDinterwordspacing

\bibitem{han2025multiuser}
\BIBentryALTinterwordspacing
W.~Han, K.~Hasan, and M.~R. Yuce, ``{A Robust Real-Time Multiuser Gesture
  Recognition System for Human--Computer Interaction Using mmWave Radar
  Sensors},'' \emph{IEEE Transactions on Instrumentation and Measurement},
  vol.~74, pp. 1--12, 2025, art. no. 9525412. [Online]. Available:
  \url{https://doi.org/10.1109/tim.2025.3582311}
\BIBentrySTDinterwordspacing

\bibitem{feng2026micromotion}
\BIBentryALTinterwordspacing
H.~Feng, H.~Li, W.~Zhu, D.~Li, and Y.~Huang, ``{Micro-motion enhanced
  multi-person activity recognition with millimeter-wave radar},''
  \emph{Measurement}, vol. 258, 2026, art. no. 119090. [Online]. Available:
  \url{https://doi.org/10.1016/j.measurement.2025.119090}
\BIBentrySTDinterwordspacing

\bibitem{dang2024multiperson}
\BIBentryALTinterwordspacing
X.~Dang, K.~Fan, F.~Li, Y.~Tang, Y.~Gao, and Y.~Wang, ``{Multi-Person Action
  Recognition Based on Millimeter-Wave Radar Point Cloud},'' \emph{Applied
  Sciences}, vol.~14, no.~16, 2024, art. no. 7253. [Online]. Available:
  \url{https://doi.org/10.3390/app14167253}
\BIBentrySTDinterwordspacing

\bibitem{zhang2025mmhiu}
\BIBentryALTinterwordspacing
F.~Zhang, C.~Wu, A.~Zhou, and H.~Ma, ``{mmHIU: a human-to-human interaction
  understanding system based on mmWave sensing},'' in \emph{ICASSP 2025 - 2025
  IEEE International Conference on Acoustics, Speech and Signal Processing
  (ICASSP)}, 2025, pp. 1--5. [Online]. Available:
  \url{https://doi.org/10.1109/icassp49660.2025.10889352}
\BIBentrySTDinterwordspacing

\bibitem{zhou2025mmmulti}
\BIBentryALTinterwordspacing
R.~Zhou, S.~Li, H.~Zhang, C.~Liu, and J.~Sun, ``{mmMulti: Multi-person Action
  Recognition Based on Multi-task Learning Using Millimeter Waves},''
  \emph{Proceedings of the ACM on Interactive, Mobile, Wearable and Ubiquitous
  Technologies}, vol.~9, no.~2, pp. 1--25, 2025, art. no. 64. [Online].
  Available: \url{https://doi.org/10.1145/3729461}
\BIBentrySTDinterwordspacing

\bibitem{zeng2022multihar}
\BIBentryALTinterwordspacing
X.~Zeng, Y.~Shi, and A.~Zhou, ``{Multi-HAR: Human Activity Recognition in
  Multi-person Scenes Based on mmWave Sensing},'' in \emph{2022 IEEE 8th
  International Conference on Computer and Communications (ICCC)}, 2022, pp.
  1789--1793. [Online]. Available:
  \url{https://doi.org/10.1109/ICCC56324.2022.10065810}
\BIBentrySTDinterwordspacing

\bibitem{carion2020detr}
\BIBentryALTinterwordspacing
N.~Carion, F.~Massa, G.~Synnaeve, N.~Usunier, A.~Kirillov, and S.~Zagoruyko,
  ``{End-to-End Object Detection with Transformers},'' in \emph{Computer Vision
  -- ECCV 2020}, 2020, pp. 213--229. [Online]. Available:
  \url{https://arxiv.org/abs/2005.12872}
\BIBentrySTDinterwordspacing

\bibitem{meinhardt2022trackformer}
\BIBentryALTinterwordspacing
T.~Meinhardt, A.~Kirillov, L.~Leal-Taix{\'e}, and C.~Feichtenhofer,
  ``{TrackFormer: Multi-Object Tracking With Transformers},'' in
  \emph{Proceedings of the IEEE/CVF Conference on Computer Vision and Pattern
  Recognition}, 2022, pp. 8844--8854. [Online]. Available:
  \url{https://openaccess.thecvf.com/content/CVPR2022/html/Meinhardt_TrackFormer_Multi-Object_Tracking_With_Transformers_CVPR_2022_paper.html}
\BIBentrySTDinterwordspacing

\bibitem{zeng2022motr}
\BIBentryALTinterwordspacing
F.~Zeng, B.~Dong, Y.~Zhang, T.~Wang, X.~Zhang, and Y.~Wei, ``{MOTR: End-to-End
  Multiple-Object Tracking with Transformer},'' in \emph{Computer Vision --
  ECCV 2022}, 2022, pp. 659--675. [Online]. Available:
  \url{https://arxiv.org/abs/2105.03247}
\BIBentrySTDinterwordspacing

\bibitem{wei2025mapcc}
\BIBentryALTinterwordspacing
Z.~Wei, Y.~Chen, B.~Liu, and B.~Li, ``{Multiagent Adaptive Points Cloud
  Clustering For Millimeter Wave MIMO Radar},'' in \emph{2025 5th International
  Conference on Sensors and Information Technology (ICSI)}, 2025, pp. 762--766.
  [Online]. Available: \url{https://doi.org/10.1109/ICSI64877.2025.11009851}
\BIBentrySTDinterwordspacing

\bibitem{jia2020drspaam}
\BIBentryALTinterwordspacing
D.~Jia, A.~Hermans, and B.~Leibe, ``{DR-SPAAM: A Spatial-Attention and
  Auto-regressive Model for Person Detection in 2D Range Data},'' in \emph{2020
  IEEE/RSJ International Conference on Intelligent Robots and Systems (IROS)},
  2020, pp. 10\,270--10\,277. [Online]. Available:
  \url{https://arxiv.org/abs/2004.14079}
\BIBentrySTDinterwordspacing

\bibitem{qian2018widar2}
\BIBentryALTinterwordspacing
K.~Qian, C.~Wu, Y.~Zhang, G.~Zhang, Z.~Yang, and Y.~Liu, ``{Widar2.0: Passive
  Human Tracking with a Single Wi-Fi Link},'' in \emph{Proceedings of the 16th
  Annual International Conference on Mobile Systems, Applications, and
  Services}, 2018, pp. 350--361. [Online]. Available:
  \url{https://cswu.me/papers/mobisys18_widar2.0_paper.pdf}
\BIBentrySTDinterwordspacing

\bibitem{wang2025selafd}
\BIBentryALTinterwordspacing
Y.~Wang, Y.~Wang, C.~Xu, S.~Yao, and Q.~Wu, ``{SelaFD: Seamless Adaptation of
  Vision Transformer Fine-tuning for Radar-based Human Activity Recognition},''
  in \emph{ICASSP 2025 -- 2025 IEEE International Conference on Acoustics,
  Speech and Signal Processing}, 2025, pp. 1--5. [Online]. Available:
  \url{https://arxiv.org/abs/2502.04740}
\BIBentrySTDinterwordspacing

\bibitem{wang2021mactivity}
\BIBentryALTinterwordspacing
Y.~Wang, H.~Liu, K.~Cui, A.~Zhou, W.~Li, and H.~Ma, ``{m-Activity: Accurate and
  Real-Time Human Activity Recognition Via Millimeter Wave Radar},'' in
  \emph{ICASSP 2021 - 2021 IEEE International Conference on Acoustics, Speech
  and Signal Processing (ICASSP)}, 2021, pp. 8298--8302. [Online]. Available:
  \url{https://doi.org/10.1109/icassp39728.2021.9414686}
\BIBentrySTDinterwordspacing

\bibitem{yang2023mmfi}
\BIBentryALTinterwordspacing
J.~Yang, H.~Huang, Y.~Zhou, X.~Chen, Y.~Xu, S.~Yuan, H.~Zou, C.~X. Lu, and
  L.~Xie, ``{MM-Fi: Multi-Modal Non-Intrusive 4D Human Dataset for Versatile
  Wireless Sensing},'' in \emph{Advances in Neural Information Processing
  Systems}, vol.~36, 2023, pp. 18\,756--18\,768. [Online]. Available:
  \url{https://proceedings.neurips.cc/paper_files/paper/2023/hash/3baf7a39d07e9f4f1e258a412df94521-Abstract-Datasets_and_Benchmarks.html}
\BIBentrySTDinterwordspacing

\bibitem{cui2023milipoint}
\BIBentryALTinterwordspacing
H.~Cui, S.~Zhong, J.~Wu, Z.~Shen, N.~Dahnoun, and Y.~Zhao, ``{MiliPoint: A
  Point Cloud Dataset for mmWave Radar},'' in \emph{Advances in Neural
  Information Processing Systems}, vol.~36, 2023, pp. 62\,713--62\,726.
  [Online]. Available:
  \url{https://proceedings.neurips.cc/paper_files/paper/2023/hash/c60468eca9cd0b0083f0ff9d0aeb171a-Abstract-Datasets_and_Benchmarks.html}
\BIBentrySTDinterwordspacing

\bibitem{ho2024rtpose}
\BIBentryALTinterwordspacing
Y.-H. Ho, J.-H. Cheng, S.~Y. Kuan, Z.~Jiang, W.~Chai, H.-W. Huang, C.-L. Lin,
  and J.-N. Hwang, ``{RT-Pose: A 4D Radar Tensor-Based 3D Human Pose Estimation
  and Localization Benchmark},'' in \emph{Computer Vision -- ECCV 2024}, 2025,
  pp. 107--125. [Online]. Available: \url{https://arxiv.org/abs/2407.13930}
\BIBentrySTDinterwordspacing

\bibitem{lee2023hupr}
\BIBentryALTinterwordspacing
S.-P. Lee, N.~P. Kini, W.-H. Peng, C.-W. Ma, and J.-N. Hwang, ``{HuPR: A
  Benchmark for Human Pose Estimation Using Millimeter Wave Radar},'' in
  \emph{2023 IEEE/CVF Winter Conference on Applications of Computer Vision
  (WACV)}, 2023, pp. 5704--5713. [Online]. Available:
  \url{https://arxiv.org/abs/2210.12564}
\BIBentrySTDinterwordspacing

\bibitem{xie2023mmpoint}
\BIBentryALTinterwordspacing
Q.~Xie, Q.~Deng, T.-Y. Cheng, P.~Zhao, A.~Patel, N.~Trigoni, and A.~Markham,
  ``{mmPoint: Dense Human Point Cloud Generation from mmWave},'' in
  \emph{Proceedings of the 34th British Machine Vision Conference
  (BMVC)}.\hskip 1em plus 0.5em minus 0.4em\relax BMVA, 2023. [Online].
  Available: \url{https://www.cs.ox.ac.uk/files/14371/BMVC-2023-mmPoint.pdf}
\BIBentrySTDinterwordspacing

\bibitem{luiten2020hota}
\BIBentryALTinterwordspacing
J.~Luiten, A.~O{\v{s}}ep, P.~Dendorfer, P.~Torr, A.~Geiger, L.~Leal-Taix{\'e},
  and B.~Leibe, ``{HOTA: A Higher Order Metric for Evaluating Multi-Object
  Tracking},'' \emph{International Journal of Computer Vision}, vol. 129,
  no.~2, pp. 548--578, 2021. [Online]. Available:
  \url{https://arxiv.org/abs/2009.07736}
\BIBentrySTDinterwordspacing

\end{thebibliography}
\end{document}